\documentclass[10pt,twocolumn,letterpaper]{article}
\usepackage[pagenumbers]{cvpr}
\usepackage{array}
\usepackage{multirow}

\definecolor{cvprblue}{rgb}{0.21,0.49,0.74}
\usepackage[pagebackref,breaklinks,colorlinks,allcolors=cvprblue]{hyperref}
\hypersetup{
    pdftitle={FATE-GCD: Auditing How Re-Clustering Changes Method Comparisons in Generalized Category Discovery},
    pdfauthor={Mingfu Yan, Jiancheng Huang, Jiaqi Lin, Linxiao Shi, Yi Huang, Yuqi Peng, Qiang Zhou, Shifeng Chen}
}
\def\confName{CVPR}
\def\confYear{2027}

\newcommand{\method}{\textsc{FATE-GCD}}
\newcommand{\deltagap}{\Delta_{\mathrm{gap},T}}
\newcommand{\deltagapg}{\Delta_{\mathrm{gap},G}}
\newcommand{\deltaint}{\Delta_I}
\newcommand{\score}[2]{S_{#1#2}}
\newcommand{\pp}{\,\mathrm{pp}}
\newcolumntype{L}[1]{>{\raggedright\arraybackslash}p{#1}}
\DeclareMathOperator{\Fit}{Fit}

\title{FATE-GCD: Auditing How Re-Clustering Changes Method Comparisons in Generalized Category Discovery}

\author{
    Mingfu Yan\textsuperscript{1,2}\quad
    Jiancheng Huang\textsuperscript{2}\quad
    Jiaqi Lin\textsuperscript{3}\quad
    Linxiao Shi\textsuperscript{2}\\
    Yi Huang\textsuperscript{2}\quad
    Yuqi Peng\textsuperscript{4}\quad
    Qiang Zhou\textsuperscript{1,5,6}\thanks{Corresponding authors: Qiang Zhou, Shifeng Chen.}\quad
    Shifeng Chen\textsuperscript{2,7}\footnotemark[1]\\[0.4em]
    \parbox{0.96\textwidth}{\centering\normalsize
        \textsuperscript{1}Southeast University\\
        \textsuperscript{2}Shenzhen Institutes of Advanced Technology, Chinese Academy of Sciences\\
        \textsuperscript{3}Tsinghua University\qquad
        \textsuperscript{4}University of Arizona\qquad
        \textsuperscript{5}Purple Mountain Laboratories\\
        \textsuperscript{6}Engineering Research Center of Blockchain Application, Supervision and Management
        (Southeast University), Ministry of Education\\
        \textsuperscript{7}Shenzhen University of Advanced Technology
    }
}

\begin{document}

\maketitle

\begin{abstract}
Re-clustering is often treated as a neutral scoring step in generalized category discovery (GCD). However, even with the clustering algorithm held fixed, fitting it on different views can yield different assignment rules and alter the reported performance gap between methods. In a prespecified comparison on PASCAL VOC, changing only the view used to fit the evaluator shifts the DINO--CLIP gap by 5.89 adjusted Rand index (ARI) percentage points and reverses the observed lead on the same target representations. We introduce FATE-GCD, a Four-Cell Audit of Transported Evaluators for GCD, which fits an evaluator on each view and applies both evaluators to both views within each method. We separate the effect of changing the scored view from that of refitting the evaluator and quantify their interaction. Under Lloyd $K$-means and ARI, refitting narrows the DINO--CLIP gap on COCO and changes the observed lead on VOC. It widens the SimGCD--SelEx gap on Aircraft but narrows it on Cars by less than the prespecified threshold of 2 percentage points. On COCO the same assignments yield a wider gap under normalized mutual information and clustering accuracy. On all five benchmarks for learned models, Lloyd and semi-supervised $K$-means agree on the sign of the mean ARI gap change. A subsequent four-cell analysis shows that the scored view can change which method refitting favors. GCD method comparisons can therefore depend on both the fitting view and the scoring metric.
\end{abstract}

\section{Introduction}

Generalized category discovery (GCD) asks a learner to group unlabeled images from both known and novel categories \cite{vaze2022gcd,wen2023simgcd}.
To score a learned representation, researchers often fit a clustering rule, which we call the evaluator, and compare its assignments with hidden class labels.
Changing the image view changes the features being scored. If the evaluator is refitted at the same time, it becomes difficult to tell how much of the change in the gap between methods comes from refitting.

\begin{figure}[t]
    \centering
    \includegraphics[width=\linewidth]{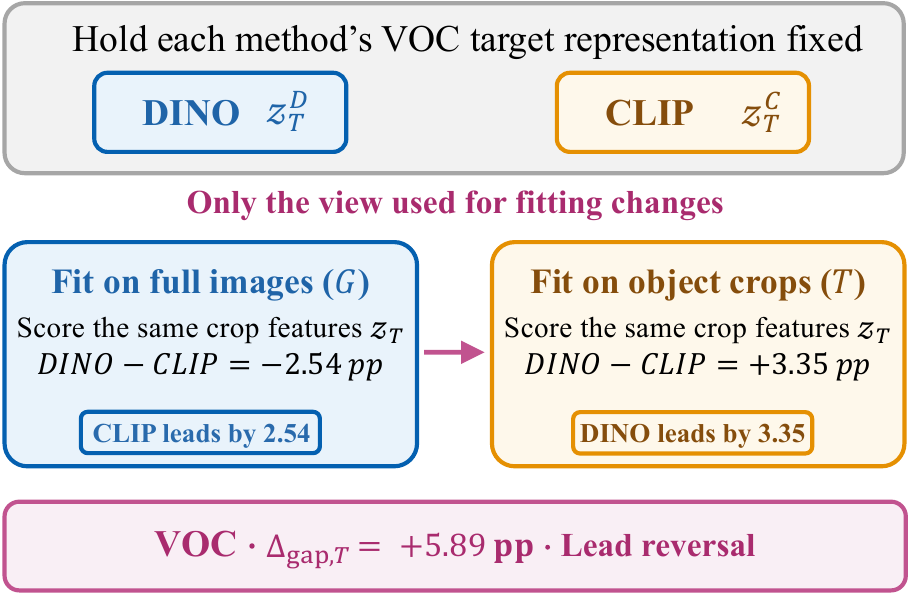}
    \caption{On the same VOC object crops ($T$), switching each encoder's $K$-means fit from full images ($G$) to $T$ shifts the ARI lead from CLIP ($2.54\pp$) to DINO ($3.35\pp$).}
    \label{fig:first-page-teaser}
\end{figure}

In PASCAL Visual Object Classes (VOC) \cite{everingham2010voc}, each annotated box identifies an object in a larger scene. We pair the full image (reference view $G$) with a crop around that object (target view $T$), as shown in Figure~\ref{fig:first-page-teaser}.
We extract features from the images alone using \mbox{two frozen encoders.} DINO learns from different views of the same image through self-distillation \cite{caron2021dino}, while CLIP learns by matching images to text descriptions \cite{radford2021clip}.
We score each encoder's crop features twice. When we fit $K$-means to the full image features, CLIP leads in adjusted Rand index (ARI) \cite{hubert1985ari}. Fitting $K$-means to the crop features instead shifts the gap by $5.89\pp$ in DINO's favor and gives DINO the lead.
The first evaluation measures how well the assignment rule transfers from full images to crops. The second measures how well the crops cluster when they also determine the rule.

\begin{figure*}[t]
    \centering
    \includegraphics[width=\textwidth]{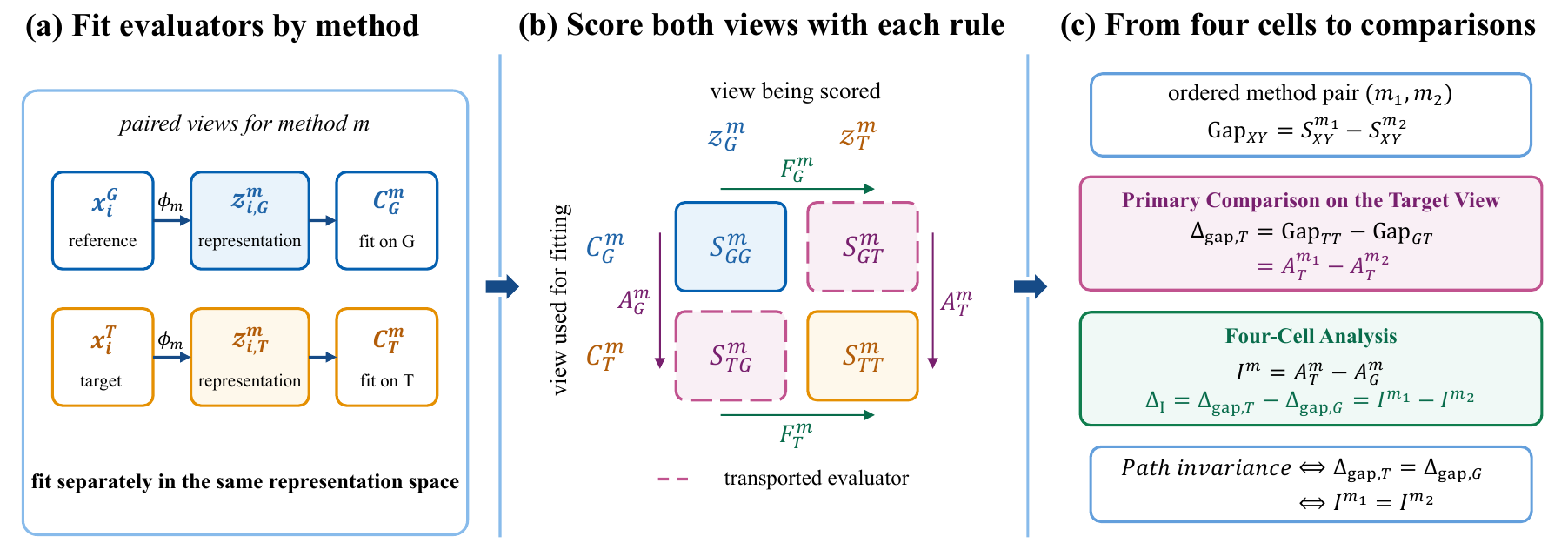}
    \caption{Overview of \method{}. (a) Each method fits an evaluator on each of two views of the same examples. (b) Applying each evaluator to both views gives four scores. Dashed cells use an evaluator fitted on the other view within the same method. (c) The four scores for each method determine how refitting changes the gap between methods on each scored view.}
    \label{fig:overview}
\end{figure*}

Scoring only the crops leaves open whether refitting would also favor DINO if we scored the full images. We introduce \method{} to examine how the effect of refitting depends on the view being scored (Figure~\ref{fig:overview}).
Within each method, we fit an evaluator on each view and apply both fitted rules to both sets of features. Comparing the two rules on the same features isolates the effect of refitting. Comparing the two views under the same rule isolates the effect of changing the scored features.
We define a method's interaction as the difference between its refitting effects on the target and reference views. We show that refitting produces the same change in the gap between two methods on both scored views exactly when their interactions are equal.

Our four prespecified comparisons measure how refitting changes the gap on the target view. On COCO and VOC, two datasets with annotated objects in everyday scenes \cite{lin2014coco,everingham2010voc}, we select objects from novel classes. With both encoders frozen, we can trace any change in their gap on the same crops to the change in clustering rules.
We then ask whether refitting also affects comparisons between methods trained for category discovery. SimGCD learns a classifier for known and novel categories \cite{wen2023simgcd}, while SelEx uses a hierarchy of pseudo-labels to train its representation \cite{rastegar2024selex}. We evaluate their representations on Stanford Cars and FGVC-Aircraft \cite{krause2013cars,maji2013aircraft}, where the task is to distinguish closely related car models or aircraft variants and the unlabeled images include both known and novel classes.
We subsequently used the four scores for each method to examine whether refitting favored the same method on both views. On Aircraft, switching the $K$-means fit from full images to crops shifted the ARI gap toward SimGCD when we scored full images and toward SelEx when we scored crops.
Code is available at \mbox{\url{https://github.com/MingfuYAN/FATE-GCD}}.

\section{Related Work}

GCD generalizes novel category discovery to an unlabeled population containing both known and novel categories \cite{vaze2022gcd}.
Subsequent methods alter representation learning, the mechanism that produces assignments, or both.
SimGCD contrasts a learned parametric classifier with semi-supervised $K$-means on a common representation, whereas SelEx and contrastive mean-shift learning modify representation learning through self-expertise and neighborhood-based mean-shift updates, respectively \cite{wen2023simgcd,rastegar2024selex,choi2024cms}.
These methods evaluate the learned representation and assignment mechanism as parts of an end-to-end pipeline.
\method{} holds the evaluator family fixed within each audit and varies the view used for fitting independently of the view being scored.
Hungarian alignment is a separate step that permutes cluster identifiers after the evaluator has produced its assignments \cite{vaze2022gcd,kuhn1955hungarian}.

Even when two methods use the same clustering algorithm, fitting it to different representations can yield different assignment rules.
$\mu$GCD \cite{vaze2023norep} shows that category discovery depends on whether a representation supports the taxonomy specified by the labeled data.
Recent methods modify how models learn and organize visual representations \cite{tang2026bia,yang2026tar,tang2026coge,bian2026foundation,duan2026learning} or how they relate novel categories to known ones \cite{an2023generalized,an2024transfer,shi2024unified,wang2025prior}.
Others modify the training objective or the prediction rule itself \cite{an2025unleashing,han2025ncgcd,han2026analogical,tang2025congcd,liu2025rlcd}.
Studies also examine category discovery under domain shifts \cite{wang2025hilo,wen2024crow}, in continual learning settings \cite{han2026goal,li2026learning}, and in time series \cite{gautam2026tgcd}.
These scores typically reflect both the representation and the assignment rule.

Such end-to-end comparisons do not isolate the contribution of evaluator refitting.
\method{} complements them by examining how the interaction between fitting and scoring within each method affects the gap between methods.
It introduces no new method for representation learning, object-centric processing, or background removal.
The paired-view constructions only instantiate the audit.

\section{\method: Auditing the GCD Evaluation Path}

\subsection{Paired Views and Fitted Evaluators}

Let $\{(x_i^G,x_i^T,y_i)\}_{i=1}^n$ denote $n$ evaluation examples, each with two views and a class label.
$G$ denotes the reference view, and $T$ denotes the target view produced by a prespecified construction.
Method $m$ maps each view of example $i$ to a representation
\begin{equation}
z_{i,V}^{m}=\phi_m(x_i^V), \quad V\in\{G,T\}.
\end{equation}
We write $z_V^m=\{z_{i,V}^m\}_{i=1}^n$ for the representations on view $V$ and $y=\{y_i\}_{i=1}^n$ for the corresponding class labels.
Let $\mathcal{L}_V^m$ denote any auxiliary labeled examples used for fitting. On each view, we fit a separate evaluator
\begin{equation}
C_V^m=\Fit\!\left(z_V^m,\,\mathcal{L}_V^m\right),
\qquad V\in\{G,T\}.
\label{eq:fit}
\end{equation}
For Lloyd $K$-means, $\mathcal{L}_V^m=\varnothing$. For semi-supervised $K$-means (SSKM), we use the same labeled examples from known classes (Old) for both fits and extract their features from the corresponding view. We score only the unlabeled evaluation examples.
Both evaluators operate in the same feature space for method $m$ (Figure~\ref{fig:overview}(a)).
We \emph{transport} a fitted evaluator by applying it to features from \mbox{the other view.}
We never move centroids or coordinates between methods whose representations may have different dimensions or semantics.

For clustering metric $\mathcal{M}$, define
\begin{equation}
S_{XY}^{m}=\mathcal{M}\!\left(y, C_X^m(z_Y^m)\right),
\quad X,Y\in\{G,T\}.
\label{eq:cell}
\end{equation}
In $S_{XY}^{m}$, $X$ is the view used for fitting and $Y$ the view being scored.
For clustering accuracy (ACC), $\mathcal{M}$ uses a Hungarian mapping from clusters to classes estimated on $X$ and held fixed across both scored views.
The primary comparison uses $\score{G}{T}$ and $\score{T}{T}$ (Figure~\ref{fig:overview}(b)).
Including $\score{G}{G}$ and $\score{T}{G}$ lets us compare refitting effects across views.

\subsection{Four-Cell Contrasts and Their Interaction}

With the evaluator fixed, changing the scored view gives
\begin{equation}
F_G^m = S_{GT}^m-S_{GG}^m,
\quad
F_T^m = S_{TT}^m-S_{TG}^m.
\label{eq:f}
\end{equation}
With the scored view fixed, refitting the evaluator gives
\begin{equation}
A_G^m = S_{TG}^m-S_{GG}^m,
\quad
A_T^m = S_{TT}^m-S_{GT}^m.
\label{eq:a}
\end{equation}
The subscript identifies the view held fixed for fitting in $F_V^m$ and for scoring in $A_V^m$.
We measure the interaction between these two effects by the difference-in-differences
\begin{equation}
I^m=A_T^m-A_G^m=F_T^m-F_G^m=S_{TT}^m-S_{GT}^m-S_{TG}^m+S_{GG}^m.
\label{eq:interaction}
\end{equation}
When $I^m=0$, refitting changes the score by the same amount on both views for the chosen metric.
The evaluators $C_G^m$ and $C_T^m$ may still produce different assignments.
$A_T^m$ measures the effect of refitting on the target view alone.

Both paths from $S_{GG}^m$ to $S_{TT}^m$ yield the same contrast
\begin{equation}
D^m=S_{TT}^m-S_{GG}^m=F_G^m+A_T^m=A_G^m+F_T^m.
\label{eq:d}
\end{equation}
The first decomposition changes the scored view before refitting the evaluator, whereas the second reverses this order. Both use the same four scores.

\begin{figure*}[t]
    \centering
    \includegraphics[width=0.8\textwidth]{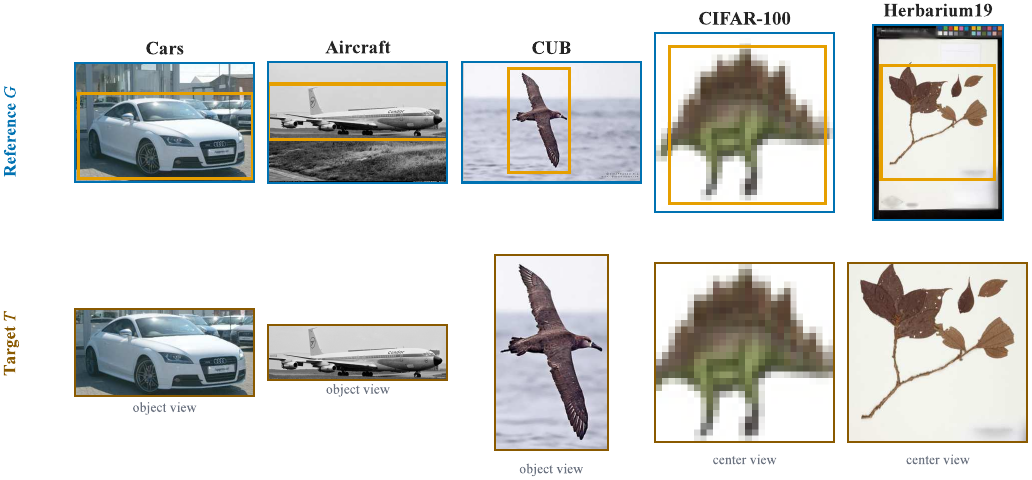}
    \caption{Paired views for the five benchmarks used to evaluate learned models. On Cars, Aircraft, and CUB, we crop each image around the annotated bounding box. On CIFAR-100 and Herbarium19, which lack bounding boxes, we use prespecified center crops to examine whether the findings extend to other benchmarks and view constructions.}
    \label{fig:paired-views}
\end{figure*}

\subsection{Consequences for Pairwise\texorpdfstring{\newline}{ }Method Comparisons}

For an ordered pair of methods $(m_1,m_2)$, define the method gap in cell $(X,Y)$ as
\begin{equation}
\mathrm{Gap}_{XY}
=S_{XY}^{m_1}-S_{XY}^{m_2},
\quad X,Y\in\{G,T\}.
\label{eq:cell-gap}
\end{equation}
The method ordering fixes the sign convention throughout.
For a fixed scored view $Y$, switching from an evaluator fitted on $G$ to one fitted on $T$ changes the gap by
\begin{equation}
\Delta_{\mathrm{gap},Y}=\mathrm{Gap}_{TY}-\mathrm{Gap}_{GY}=A_Y^{m_1}-A_Y^{m_2},\;Y\in\{G,T\}.
\label{eq:gap-general}
\end{equation}
Thus, the change in the gap equals the difference between the two methods' refitting effects (Figure~\ref{fig:overview}(c)).
Both methods' scores may increase after refitting, yet their gap changes whenever those increases differ.

We write the prespecified gap change on the target view and its counterpart on the reference view as
\begin{equation}
\begin{aligned}
\deltagap&=\mathrm{Gap}_{TT}-\mathrm{Gap}_{GT},\\
\deltagapg&=\mathrm{Gap}_{TG}-\mathrm{Gap}_{GG}.
\end{aligned}
\label{eq:gap}
\end{equation}
Both $\mathrm{Gap}_{GT}$ and $\mathrm{Gap}_{TT}$ compare the same target representations. For $\mathrm{Gap}_{GT}$, each method retains the evaluator fitted on $G$. For $\mathrm{Gap}_{TT}$, each method refits its evaluator on $T$.
Evaluators are never shared or \mbox{transferred between methods.}

The gap shifts on the two scored views differ by
\begin{equation}
\deltaint=\deltagap-\deltagapg=I^{m_1}-I^{m_2}.
\label{eq:gap-interaction}
\end{equation}
We call the comparison path invariant when evaluator refitting changes the method gap identically on the two scored views.
By Equation~\eqref{eq:gap-interaction}, this is the condition $\deltaint=0$, or equivalently $I^{m_1}=I^{m_2}$. With equal nonzero interactions, the effect of refitting varies across views within each method, but the gap shifts by the same amount \mbox{on both views.}

On the target view, refitting reverses the lead when $\mathrm{Gap}_{GT}\mathrm{Gap}_{TT}<0$.
When their product is positive, refitting compresses the absolute gap if $|\mathrm{Gap}_{TT}|<|\mathrm{Gap}_{GT}|$ and expands it if $|\mathrm{Gap}_{TT}|>|\mathrm{Gap}_{GT}|$.
If either gap is zero, the comparison reaches a tie boundary.
Changes with $|\deltagap|<\tau$ fall below the prespecified magnitude threshold for the target view.

\section{Experiments}

\subsection{Datasets and Methods}

The four prespecified comparisons in Table~\ref{tab:primary-settings} use two complementary settings. In the first, two frozen encoders represent the same images, so any change in their relative scores across evaluator fits occurs without retraining either encoder. In the second, we ask whether the same choice affects comparisons between models trained to discover categories in a mixed population of known (Old) and novel (New) classes.

\subsubsection{Frozen encoders on COCO and VOC.}
We use prespecified subsets of COCO train2017 and VOC2007 trainval that contain only novel classes and are disjoint from the exploratory data \cite{lin2014coco,everingham2010voc}.
For DINO ViT-B/16 we take the 768-dimensional class token (CLS) \cite{caron2021dino}. For CLIP ViT-B/32 we take the 768-dimensional visual pooler output before the learned projection \cite{radford2021clip}.
We $\ell_2$-normalize both representations. Feature extraction and clustering use only images, with no class names, text prompts, or evaluation labels.

\subsubsection{Learned GCD methods on Cars and Aircraft.}
We train SimGCD and SelEx \cite{wen2023simgcd,rastegar2024selex} on Stanford Cars and FGVC-Aircraft \cite{krause2013cars,maji2013aircraft} and score the unlabeled Old and New examples together.
For each method and dataset we use three training seeds ($0,1,2$), 200 epochs, a batch size of 128, and a DINO ViT-B/16 backbone with the prespecified training recipe for that method.
All checkpoints met the prespecified eligibility criteria. We evaluate each seed's final checkpoint.
Appendices~\ref{app:populations} and~\ref{app:training} detail the \mbox{datasets and training.}

\subsubsection{Comparisons on the target view.}
For each encoder or trained model we fit Lloyd $K$-means \cite{lloyd1982least} separately on each view with known $K$, ten evaluator seeds, 20 initializations per seed, and at most 300 iterations.
For each method, we measure how refitting changes the score on fixed target representations. The difference between these changes is the primary endpoint $\deltagap$ in Equation~\eqref{eq:gap}. ARI is the primary metric because it is invariant to permutations of cluster identifiers \cite{hubert1985ari}.
We report datasets separately because populations, representations, and resampling units differ across studies.

\begin{table}[t]
\centering
\small
\setlength{\tabcolsep}{6pt}
\begin{tabular}{@{}llrr@{}}
\toprule
Dataset & Ordered gap & Rows (sources) & $K$ \\
\midrule
\multicolumn{4}{@{}l}{\textit{Frozen representations}} \\
COCO & DINO--CLIP & 5,894 (5,746) & 40 \\
VOC & DINO--CLIP & 800 (784) & 10 \\
\midrule
\multicolumn{4}{@{}l}{\textit{Learned GCD methods}} \\
Cars & SimGCD--SelEx & 6,144 (6,144) & 196 \\
Aircraft & SimGCD--SelEx & 5,001 (5,001) & 100 \\
\bottomrule
\end{tabular}
\caption{Prespecified comparisons on the target view. Parentheses give the number of unique source images.}
\label{tab:primary-settings}
\end{table}

\begin{table*}[t]
\centering
\small
\setlength{\tabcolsep}{2pt}

\begin{tabular}{@{}llrrrrccl@{}}
\toprule
Evaluation & Endpoint / order & \shortstack{Gap\\(fit on $G$)} & \shortstack{Gap\\(fit on $T$)} & $\deltagap$ & 95\% interval & $c_{\mathrm{boot}}$ & \shortstack{Seed\\agree.} & Interpretation \\
\midrule
\multirow{2}{*}{Frozen repr.}
& COCO, DINO $-$ CLIP & $+11.066$ & $+6.956$ & $-4.109$ & $[-5.304,-3.235]$ & $100.0\%$ & $89/100$ & Compression \\
& VOC, DINO $-$ CLIP & $-2.543$ & $+3.347$ & $+5.890$ & $[+3.125,+8.576]$ & $100.0\%$ & $90/100$ & Lead reversal \\
\midrule
\multirow{2}{*}{Learned GCD}
& Cars, SimGCD $-$ SelEx & $-6.247$ & $-4.646$ & $+1.601$ & $[+0.894,+3.193]$ & $99.93\%$ & $9/9$ & \shortstack{Below $2\pp$\\threshold} \\
& Aircraft, SimGCD $-$ SelEx & $-1.356$ & $-12.002$ & $-10.646$ & $[-14.594,-6.144]$ & $100.0\%$ & $9/9$ & Expansion \\
\bottomrule
\end{tabular}
    \caption{Four prespecified ARI endpoints on the target view in percentage points. We report $\deltagap$, 95\% bootstrap percentile intervals, descriptive direction concentration $c_{\mathrm{boot}}$, and sign agreement across seed pairs. Values are computed before rounding.}
\label{tab:endpoints}
\end{table*}
\subsubsection{Auditing GCD methods in practice.}
To audit a GCD method against a baseline, choose two views that reflect the research question. For example, pair each object crop with its source image to study cropping. Keep both models fixed and extract features from the same paired examples. Use the same clustering algorithm and metric for both methods. For each method, fit an evaluator on each view and apply both evaluators to both sets of features. Report each method's native inference \mbox{results when available.}

If fitting on the target set is permitted, report $\mathrm{Gap}_{TT}$ to compare how well the target representations cluster. Use $\mathrm{Gap}_{GT}$ to assess how well a rule fitted on the reference view transfers to the target view. Specify the fitting population and metric. If the gaps have opposite signs, refitting reverses the lead. Even when the ranking holds, the difference between the gaps shows how much the lead changes.

The two target scores per method suffice for the primary comparison. To check whether refitting favors the same method on both views, also apply both evaluators to the reference view. Opposite signs for $\deltagapg$ and $\deltagap$ mean that refitting favors different methods, even if one method leads in all four cells.
Appendix~\ref{app:reporting} gives \mbox{a reporting template.}

\subsection{Paired-View Constructions}

For the four primary comparisons and the CUB sensitivity analysis, $G$ is the full image and $T$ is a deterministic object-centric crop constructed from the benchmark bounding box. The boxes define the diagnostic views and supply no labels to the evaluator.
For CIFAR-100 and Herbarium19, which lack bounding box annotations, we use prespecified deterministic center crops. Figure~\ref{fig:paired-views} shows example pairs from the five benchmarks for learned models \cite{krause2013cars,maji2013aircraft,wah2011cub,krizhevsky2009cifar,tan2019herbarium}.
The object crops change the context, scale, and composition together. We examine the contribution of cropping and masking separately on Aircraft below.

\subsection{Uncertainty and Reporting Protocol}

For the prespecified endpoints in Table~\ref{tab:endpoints}, bootstrap replicates reuse saved assignments. These intervals are conditional on the evaluated representations, fitted evaluators, and observed training seeds where applicable.
For frozen encoders, we draw 10,000 paired bootstrap samples of source images \cite{efron1979bootstrap}. We sample all rows from each image together, with the same multiplicities across encoders and views. Within each replicate, we average over the ten $K$-means seeds.
For learned models, we draw 10,000 hierarchical bootstrap samples over classes, source images, and training seeds.
Training seeds are resampled independently by method, paired cells remain coupled, and $K$-means seeds are averaged.
To assess sign agreement, we first average $A_T$ over the ten evaluator seeds for each training run and then compare the two methods across all $3\times3$ pairs of training seeds. The nine comparisons are dependent because each training run contributes to three of them.

We define $c_{\mathrm{boot}}$ as the fraction of the 10,000 bootstrap replicates in which $\deltagap$ has the same sign as the point estimate. This measure of directional stability serves neither as a $p$-value nor as a separate inferential criterion.
With the prespecified threshold $\tau=0.02$ on the ARI scale ($2\pp$), we report $\deltagap$, its 95\% percentile interval, $c_{\mathrm{boot}}$, and sign agreement across seed pairs separately.
An endpoint meets all three prespecified criteria when $|\deltagap|\geq\tau$, its 95\% bootstrap percentile interval excludes zero, and the seed pairs meet the agreement criterion for that evaluation.
For frozen encoders, we pair each $K$-means seed for DINO with each seed for CLIP. The gap change must match the sign of the point estimate for at least 80 of the 100 pairs. For learned models, at least 8 of the 9 pairs of training seeds must yield gap changes of the same sign.
The intervals and stability summaries for learned models remain conditional on the three observed training seeds and do not characterize variation across other seeds.

After completing the primary analysis, we repeated the bootstrap on COCO, VOC, and Aircraft with the features held fixed and Lloyd $K$-means refitted in every draw. We used 1,000 paired resamples per dataset, preserving the sampling units above and sharing the sampled examples across methods and views. In each draw we fitted evaluators on both views with the original $K$ and ten evaluator seeds, then scored the resampled target examples. We recorded both the change in the gap and whether its two values had the signs and ordering observed on the original sample. This analysis captures variability in clustering on a resampled population with the trained encoders held fixed.

\subsection{Sensitivity Analyses}

We prespecified a comparison of Lloyd $K$-means and SSKM on Cars, Aircraft, CUB, CIFAR-100, and Herbarium19. We use the same labeled Old examples for both SSKM fits. In this sensitivity analysis, we evaluate all nine pairs of training seeds separately for each of the ten shared evaluator seeds, giving 90 combinations per dataset. After the primary analysis, we examined other clustering rules, varied the target view on Aircraft, and compared four additional learned methods.

We fitted diagonal Gaussian mixture models (GMMs) and spectral clustering on unlabeled features. For spectral clustering, a Nystr\"om extension maps features from the other view into the fitted embedding, where the original \mbox{$K$-means} rule assigns clusters. We applied Ward clustering and the selective neighbor clustering (SNC) algorithm introduced in CiPR \cite{hao2024cipr} to labeled and unlabeled features. Only SNC used the Old class labels. For both, we assigned each example from the other view to the cluster of its nearest fitted neighbor. All scores use unlabeled examples.

After finalizing the primary endpoints, we computed $A_G$, $I$, $\deltagapg$, and $\deltaint$ from the saved assignments. Their descriptive intervals use 10,000 paired bootstrap draws with assignments held fixed, as in the primary analysis.

\subsection{Results}

\begin{figure}[t]
    \centering
    \includegraphics[width=\linewidth]{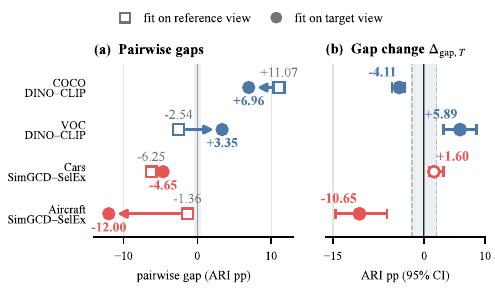}
    \caption{Prespecified ARI gaps on the target view (pp). (a) Gaps with evaluators fitted on each view. (b) Changes in the gap after refitting, with 95\% bootstrap percentile intervals. The shaded region marks $|\deltagap|<2\pp$.}
    \label{fig:endpoints}
\end{figure}

COCO, VOC, and Aircraft meet the prespecified ARI criteria for magnitude, uncertainty, and seed agreement (Table~\ref{tab:endpoints}, Figure~\ref{fig:endpoints}). On Cars the direction is consistent across seeds, but the shift falls below $2\pp$.

\subsubsection{Frozen encoders on COCO and VOC.}

On COCO, refitting narrows DINO's ARI lead over CLIP from $11.07$ to $6.96\pp$. The 95\% interval for the gap change is $[-7.29,-1.21]\pp$ when evaluators are refitted in each draw. DINO retains a smaller lead in 99.7\% of draws.

On VOC, DINO's ARI ($\times 100$) on the crops rises from 82.93 to 87.59, while CLIP's falls from 85.48 to 84.24. The gap moves from $-2.54$ to $+3.35\pp$. The $+5.89\pp$ shift has a 95\% interval of $[+0.03,+13.17]\pp$ under refitting.
In 97.6\% of the 1,000 bootstrap draws, refitting shifts the gap toward DINO. A shift in this direction can narrow CLIP's lead even when CLIP stays ahead. In 52.4\% of draws, CLIP leads when the centers are fitted to full images and DINO leads when they are fitted to crops, reproducing the reversal observed in the original sample.

\subsubsection{Learned methods on Cars and Aircraft.}

On Aircraft, refitting Lloyd $K$-means on the crops raises SimGCD's ARI ($\times 100$) from 14.06 to 19.27 and SelEx's from 15.42 to 31.27. SelEx's lead widens from $1.36$ to $12.00\pp$, a signed gap change of $-10.65\pp$. The shift is negative in all nine training seed pairs. With refitting in each bootstrap draw, the 95\% interval for the signed change is $[-13.10,-3.12]\pp$, and SelEx retains and widens its lead in 77.0\% of draws. On Cars, all nine pairs agree on the direction of the $+1.60\pp$ shift, which falls below the prespecified ARI threshold.

For the Aircraft cropping controls, we kept the encoders fixed and compared three target fits against a common fit on full images within each method. Masking pixels outside the object box at the original scale shifted the SimGCD minus SelEx gap by $+0.04\pp$, compared with $-10.65\pp$ for cropping alone and $-10.53\pp$ for cropping the masked image. Both crops change object scale \mbox{and composition together.}

We evaluated four more methods on both datasets with the same views and three training seeds each. On Aircraft, the mean ARI gap between the original GCD baseline \cite{vaze2022gcd} and SimGCD moved from $-3.58$ to $+3.13\pp$ under Lloyd and from $-2.45$ to $+5.09\pp$ under SSKM. The baseline overtook SimGCD in all nine seed pairs under each evaluator. SimGCD led on Cars \mbox{under both fits.}

\begin{figure}[t]
    \centering
    \includegraphics[width=\linewidth]{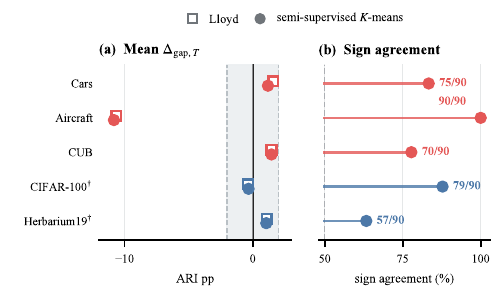}
    \caption{Evaluator sensitivity across five benchmarks. (a) Mean $\deltagap$ under Lloyd and semi-supervised $K$-means. Shading marks $|\deltagap|<2\pp$. (b) Percentage of the 90 seed combinations for which the SSKM gap change has the same sign as its mean on that dataset. Daggers indicate that the target view \mbox{is a center crop.}}
    \label{fig:evaluator-robustness}
\end{figure}

{\widowpenalty=10000
AFGCD \cite{xu2025distracted} widened its Aircraft lead over SimGCD by $8.90\pp$ under Lloyd and $9.42\pp$ under SSKM. RLCD \cite{liu2025rlcd} and DebGCD \cite{liu2025debgcd} each lost their lead over SelEx in six of nine seed pairs under each evaluator. Mean gap shifts were $-10.34$ and $-8.80\pp$ under Lloyd and $-9.43$ and $-8.47\pp$ under SSKM.
Appendix Table~\ref{tab:extended-methods} reports all eight method pairs.
\par}

\begin{table*}[t]
\centering
\begin{tabular}{@{}l rrr rrr rrr@{}}
\toprule
 & \multicolumn{3}{c}{ARI} & \multicolumn{3}{c}{NMI} & \multicolumn{3}{c}{ACC} \\
\cmidrule(lr){2-4}\cmidrule(lr){5-7}\cmidrule(l){8-10}
Dataset & Ref. & Tgt. & Change & Ref. & Tgt. & Change & Ref. & Tgt. & Change \\
\midrule
COCO     & $+11.07$ & $+6.96$ & $-4.11$ & $+2.35$ & $+5.24$ & $+2.89$ & $+3.91$ & $+6.46$ & $+2.55$ \\
VOC      & $-2.54$ & $+3.35$ & $+5.89$ & $-3.52$ & $-1.83$ & $+1.68$ & $-2.99$ & $+2.72$ & $+5.71$ \\
Cars     & $-6.25$ & $-4.65$ & $+1.60$ & $-3.99$ & $-2.56$ & $+1.44$ & $-4.20$ & $-1.69$ & $+2.51$ \\
Aircraft & $-1.36$ & $-12.00$ & $-10.65$ & $-6.63$ & $-11.09$ & $-4.46$ & $-6.53$ & $-11.26$ & $-4.73$ \\
\bottomrule
\end{tabular}
\caption{Method gaps on the same target examples under Lloyd $K$-means (percentage points). Ref.\ and Tgt.\ identify the view used to fit the evaluator. Change is the Tgt.\ gap minus the Ref.\ gap, computed before rounding. Gaps are DINO minus CLIP on COCO and VOC, and SimGCD minus SelEx on Cars and Aircraft. Each metric uses the same assignments and seed aggregation.}
\label{tab:metrics}
\end{table*}

\subsubsection{Gap Shifts Across Metrics.}
Table~\ref{tab:metrics} reports ARI, normalized mutual information (NMI), and ACC for the same assignments. We normalize mutual information by the arithmetic mean of the class and cluster entropies. For ACC, we map clusters to classes using the evaluation labels and assignments on the \mbox{view used for fitting.}

On COCO, DINO's lead narrows by $4.11\pp$ under ARI but widens by $2.89\pp$ under NMI and $2.55\pp$ under ACC.
For CLIP, refitting on the crops reduces the fraction of pairs from different classes assigned to the same cluster from 15.97\% to 2.25\%, averaged over ten evaluator seeds. At the same time, the fraction of pairs from the same class assigned to different clusters rises from 48.37\% to 66.83\%. Both changes are smaller for DINO.
CLIP gains more in ARI because it corrects many more erroneous merges, even after accounting for the extra splits. Under NMI, the greater fragmentation of CLIP's classes leaves it with a smaller gain than DINO. When metrics disagree, comparing these two error rates under each fit requires only the saved assignments and evaluation labels for the same target examples.

On VOC, DINO overtakes CLIP under ARI and ACC and narrows CLIP's lead under NMI. All three metrics show a wider SelEx lead on Aircraft. On Cars, the ACC gap shifts by $+2.51\pp$ and ARI by $+1.60\pp$. The prespecified $2\pp$ threshold applies only to ARI.
Appendix Table~\ref{tab:secondary-crossing} gives all four cells for NMI and ACC.

\begin{figure}[t]
    \centering
    \includegraphics[width=\linewidth]{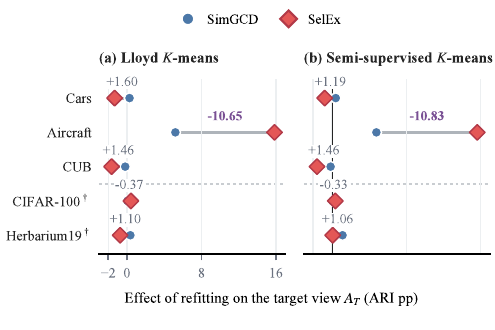}
    \caption{Change in each method's target score after refitting ($A_T$) under (a) Lloyd and (b) semi-supervised $K$-means. Points average three training and ten evaluator seeds. The difference between the two methods gives $\deltagap$. Both panels use the scale in (a). Daggers mark datasets with center crops.}
    \label{fig:method-effects}

\end{figure}

\subsubsection{Sensitivity to the clustering rule.}

Lloyd and SSKM agree on the sign of the mean ARI gap change on all five benchmarks for learned models (\mbox{Figure}~\ref{fig:evaluator-robustness}). Under SSKM, the gap between SimGCD and SelEx shifts by $+1.186\pp$ on Cars and $-10.835\pp$ on Aircraft. On Aircraft, SelEx gains more than SimGCD under both rules (Figure~\ref{fig:method-effects}). On CUB, CIFAR-100, and Herbarium19, all mean shifts stay within $2\pp$. Across these three benchmarks, the SSKM gap change matches the sign of the dataset mean in 57 to 79 of the 90 seed combinations, with the weakest \mbox{agreement on Herbarium19.}

On Aircraft, spectral clustering, Ward, and SNC also widen SelEx's lead, shifting the signed gap by $-10.43$, $-10.12$, and $-12.01\pp$, respectively. On Cars, Ward and SNC narrow SelEx's lead by $3.91$ and $3.05\pp$. On VOC, refitting narrows CLIP's lead by $4.98\pp$ under the GMM and $8.47\pp$ under spectral clustering. CLIP still leads in both cases, whereas DINO overtakes it under Lloyd.
See Appendix Tables~\ref{tab:sskm-robustness} and~\ref{tab:extended-evaluators} for the full comparisons.

\begin{figure}[t]
    \centering
    \includegraphics[width=0.99\linewidth]{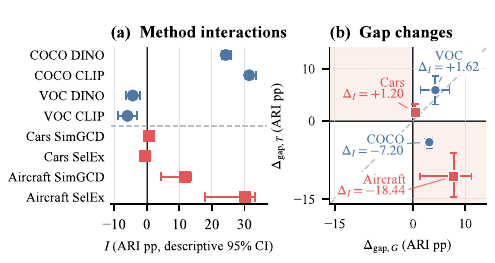}
    \caption{(a) Interaction $I=A_T-A_G$ for each method. (b) Gap changes when scoring the reference and target views, with descriptive 95\% bootstrap intervals. The diagonal marks equal changes on the two views. Shaded quadrants mark changes \mbox{in opposite directions.}}
    \label{fig:interaction}

\end{figure}

\subsubsection{Gap Shifts Across Scored Views.}

Figure~\ref{fig:interaction} compares the effects of refitting on both scored views. The interactions are $+24.24$ and $+31.44\pp$ for DINO and CLIP on COCO, and $+11.80$ and $+30.24\pp$ for SimGCD and SelEx on Aircraft. All four descriptive 95\% intervals exclude zero. On VOC the interactions are $-4.29$ and $-5.91\pp$ for DINO and CLIP, respectively. On Cars, the interactions for SimGCD and SelEx are both near zero.

On COCO, refitting shifts the DINO minus CLIP gap by $+3.09\pp$ when scoring full images and $-4.11\pp$ when scoring crops. The difference $\deltaint$ is $-7.20\pp$ (95\% interval $[-8.65,-6.12]$). On Aircraft the corresponding shifts of $+7.79$ and $-10.65\pp$ give $\deltaint=-18.44\pp$ ($[-23.35,-9.39]$).
SelEx has the higher mean ARI in all four Aircraft cells. Fitting on crops lowers both methods' scores on full images and raises both scores on crops, with a larger change for SelEx in each case.
On both datasets, the choice of scored view changes which method refitting favors. The descriptive estimates of $\deltaint$ are $+1.62\pp$ on VOC, with an interval crossing zero, and $+1.20\pp$ on Cars.
See Appendix Tables~\ref{tab:fourcells-supp} and~\ref{tab:pair-interaction} for scores and intervals.

\section{Conclusions and Limitations}

\method{} measures how refitting the evaluator changes the gap between methods on fixed representations. Under Lloyd $K$-means and ARI, refitting narrows DINO's lead on COCO, switches the observed lead on VOC, and widens \mbox{SelEx's} lead on Aircraft. On COCO, NMI and ACC show a wider lead for DINO on the same assignments. In the VOC bootstrap, refitting shifts the gap toward DINO more often than it reproduces the observed lead reversal. On Aircraft, the scored view determines which method refitting favors. We recommend reporting the gap on the same target examples under both fits, even when the ranking is unchanged.

{\widowpenalty=10000
How often refitting causes such shifts across GCD benchmarks remains unknown. Our primary Aircraft comparison uses Lloyd $K$-means for both methods, so it leaves open whether SelEx retains its lead when each method uses its own prediction rule. Masking alone had little effect on the ARI gap, but cropping changed object scale and composition together, so we cannot separate their contributions.
\par}

{
    \small
    \bibliographystyle{ieeenat_fullname}
    \bibliography{fate_gcd}
}

\clearpage
\maketitlesupplementary
\raggedbottom
\appendix
\setcounter{secnumdepth}{2}
\setcounter{table}{0}
\renewcommand{\thetable}{S\arabic{table}}
\setcounter{equation}{0}
\renewcommand{\theequation}{S\arabic{equation}}
\renewcommand{\theHtable}{supp.\arabic{table}}
\renewcommand{\theHequation}{supp.\arabic{equation}}

\section{Datasets and Paired Views}
\label{app:populations}

For each example in Table~\ref{tab:populations}, we pair the full image $G$ with a crop $T$. On the five benchmarks for learned models, semi-supervised $K$-means (SSKM) also uses a separate set of labeled examples from known classes.

\begin{table}[!ht]
\centering
\small
\setlength{\tabcolsep}{3pt}
\begin{tabular*}{\linewidth}{@{\extracolsep{\fill}}lrrrrr@{}}
\toprule
& Classes & Labeled & \multicolumn{3}{c}{Unlabeled} \\
\cmidrule(l){4-6}
Dataset & Old/New & Old & Old & New & Total \\
\midrule
COCO & 0/40 & -- & -- & 5,894 & 5,894 \\
VOC & 0/10 & -- & -- & 800 & 800 \\
\midrule
Cars & 98/98 & 2,000 & 2,001 & 4,143 & 6,144 \\
Aircraft & 50/50 & 1,666 & 1,666 & 3,335 & 5,001 \\
CUB & 100/100 & 1,498 & 1,499 & 2,997 & 4,496 \\
CIFAR-100 & 80/20 & 20,000 & 20,000 & 10,000 & 30,000 \\
Herbarium19 & 341/342 & 8,869 & 8,870 & 16,486 & 25,356 \\
\bottomrule
\end{tabular*}
\caption{Classes and examples in each comparison. We count objects on COCO and VOC and images on the other five datasets. Only unlabeled examples contribute to the scores.}
\label{tab:populations}
\end{table}

\paragraph{Frozen encoders.}
We selected 30 to 150 distinct images per novel class from COCO train2017 and VOC2007 trainval. We fixed these subsets before evaluation and excluded all images used in the exploratory analysis. Several objects can share a source image. The 5,894 COCO objects come from 5,746 images and the 800 VOC objects from 784 images. In each bootstrap draw, we sample source images and keep all objects from each sampled image together.

\paragraph{Object crops.}
On COCO, VOC, Cars, Aircraft, and CUB, we expand each annotated box by 5\% of its width on each side and 5\% of its height at the top and bottom. We clip the box to the image and round the coordinates outward. On COCO and VOC, we pad the shorter side symmetrically with RGB $(124,116,104)$ to form a square. On Cars, Aircraft, and CUB, we pass the rectangular crop directly to each method's standard preprocessing.

\paragraph{Center crops.}
CIFAR-100 and Herbarium19 lack bounding boxes. For an image of height $h$ and width $w$, we take the centered square of side $\operatorname{round}(0.875\min(h,w))$ before applying the same preprocessing as for the full image.

\newpage
\section{Training and Evaluation}
\label{app:training}

We trained SimGCD and SelEx with DINO ViT-B/16 and two views per image. Both methods used a batch size of 128, a labeled sampling rate of 50\%, a learning rate of 0.1, momentum of 0.9, and a supervised loss weight of 0.35. Table~\ref{tab:final-training-hparams} lists the settings for each dataset.

\begin{table}[!ht]
\centering
\small
\setlength{\tabcolsep}{3pt}
\begin{tabular*}{\linewidth}{@{\extracolsep{\fill}}lrrrr@{}}
\toprule
& \multicolumn{2}{c}{SimGCD} & \multicolumn{2}{c}{SelEx} \\
\cmidrule(lr){2-3}\cmidrule(l){4-5}
Dataset & Weight decay & Me-Max & Block & Smoothing \\
\midrule
Cars & $10^{-4}$ & 2 & 9 & 1.0 \\
Aircraft & $10^{-4}$ & 2 & 10 & 0.5 \\
CUB & $10^{-4}$ & 2 & 10 & 1.0 \\
CIFAR-100 & $5\times10^{-5}$ & 4 & 10 & 0.1 \\
Herbarium19 & $5\times10^{-5}$ & 1 & 10 & 1.0 \\
\bottomrule
\end{tabular*}
\caption{Training settings by dataset. Block denotes the first trainable backbone block. We used the unbalanced option in SelEx only for \mbox{Herbarium19}.}
\label{tab:final-training-hparams}
\end{table}

SimGCD updates the backbone from block 11 and changes the teacher temperature from 0.07 to 0.04 over the first 30 epochs. SelEx uses a weight decay of $5\times10^{-5}$, a temperature of 1.0, and Euclidean distance for clustering.

For each seed ($0,1,2$), we evaluated the final checkpoint after 200 epochs. All runs completed training with the specified settings and finite parameters. Evaluation scores played no role in checkpoint selection.

\paragraph{Evaluator fitting.}
For seeds $0$ to $9$, both evaluators use the same normalized features and known class count. Lloyd $K$-means uses 20 initializations and at most 300 iterations per seed. SSKM uses 10 initializations and at most 10 iterations with the same labeled Old examples on both views. We use the true labels of unlabeled examples only for scoring and statistical analysis.

\section{Reporting Template}
\label{app:reporting}

State the method order, views, fitting data, and metric. Report both target gaps and their difference with uncertainty. For example, on VOC crops, fitting Lloyd $K$-means on crops instead of full images shifts the DINO minus CLIP gap in ARI from $-2.54$ to $+3.35\pp$. The shift is $+5.89\pp$ (95\% interval $[3.12,8.58]$ from resampling source images). For an interaction analysis, give all four scores per method and both gap changes.

\begin{table*}[!t]
\centering
\small
\begin{tabular*}{\textwidth}{@{\extracolsep{\fill}}llrrrrrrr@{}}
\toprule
& & \multicolumn{4}{c}{ARI $\times 100$} & \multicolumn{2}{c}{Refitting effect (pp)} & Interaction (pp) \\
\cmidrule(lr){3-6}\cmidrule(lr){7-8}\cmidrule(l){9-9}
Dataset & Method & $S_{GG}$ & $S_{GT}$ & $S_{TG}$ & $S_{TT}$ & $A_G$ & $A_T$ & $I$ \\
\midrule
COCO & DINO & 26.17 & 21.01 & 16.02 & 35.09 & $-10.16$ & $+14.08$ & $+24.24$ \\
COCO & CLIP & 29.02 & 9.95 & 15.77 & 28.14 & $-13.25$ & $+18.19$ & $+31.44$ \\
VOC & DINO & 71.27 & 82.93 & 80.21 & 87.59 & $+8.95$ & $+4.66$ & $-4.29$ \\
VOC & CLIP & 72.80 & 85.48 & 77.48 & 84.24 & $+4.67$ & $-1.23$ & $-5.91$ \\
\midrule
Cars & SimGCD & 32.74 & 32.19 & 32.45 & 32.47 & $-0.29$ & $+0.28$ & $+0.57$ \\
Cars & SelEx & 40.09 & 38.44 & 39.40 & 37.11 & $-0.69$ & $-1.32$ & $-0.63$ \\
Aircraft & SimGCD & 35.22 & 14.06 & 28.63 & 19.27 & $-6.60$ & $+5.20$ & $+11.80$ \\
Aircraft & SelEx & 46.54 & 15.42 & 32.15 & 31.27 & $-14.39$ & $+15.85$ & $+30.24$ \\
\bottomrule
\end{tabular*}
\caption{Scores under Lloyd $K$-means. The first subscript gives the view used for fitting and the second gives the scored view. We compute $A_G=S_{TG}-S_{GG}$, $A_T=S_{TT}-S_{GT}$, and $I=A_T-A_G$ before rounding.}
\label{tab:fourcells-supp}
\end{table*}

\newpage
\section{Refitting Across Scored Views}

On Aircraft, SelEx leads SimGCD in all four cells (Table~\ref{tab:fourcells-supp}). Fitting on crops costs SelEx more than SimGCD on full images but benefits it more on crops. Its lead therefore narrows when we score full images and widens when we score crops.

\begin{table}[!ht]
\centering
\small
\setlength{\tabcolsep}{4pt}
\begin{tabular*}{\linewidth}{@{\extracolsep{\fill}}lr@{}}
\toprule
Quantity & Estimate [95\% CI] \\
\midrule
\multicolumn{2}{@{}l}{COCO, DINO$-$CLIP} \\
$\deltagapg$ & $+3.09\ [2.28,3.91]$ \\
$\deltagap$ & $-4.11\ [-5.30,-3.23]$ \\
$\deltaint$ & $-7.20\ [-8.65,-6.12]$ \\
\addlinespace
\multicolumn{2}{@{}l}{VOC, DINO$-$CLIP} \\
$\deltagapg$ & $+4.27\ [1.36,6.99]$ \\
$\deltagap$ & $+5.89\ [3.12,8.58]$ \\
$\deltaint$ & $+1.62\ [-1.52,4.87]$ \\
\addlinespace
\multicolumn{2}{@{}l}{Cars, SimGCD$-$SelEx} \\
$\deltagapg$ & $+0.40\ [-0.56,1.42]$ \\
$\deltagap$ & $+1.60\ [0.89,3.19]$ \\
$\deltaint$ & $+1.20\ [0.68,2.50]$ \\
\addlinespace
\multicolumn{2}{@{}l}{Aircraft, SimGCD$-$SelEx} \\
$\deltagapg$ & $+7.79\ [1.30,11.21]$ \\
$\deltagap$ & $-10.65\ [-14.59,-6.14]$ \\
$\deltaint$ & $-18.44\ [-23.35,-9.39]$ \\
\bottomrule
\end{tabular*}
\caption{Changes in ARI gaps and their interactions (pp) with 95\% bootstrap percentile intervals. Each gap subtracts the second method's score from the first.}
\label{tab:pair-interaction}
\end{table}

We prespecified $\deltagap$ for the four datasets in Table~\ref{tab:pair-interaction}. The subsequent analysis of $\deltagapg$ and $\deltaint$ is descriptive. All intervals in the table use 10,000 paired bootstrap draws with assignments held fixed. On COCO, VOC, and Aircraft, we also refitted the evaluators in each of 1,000 resamples in a separate sensitivity analysis.

\newpage
\section{Training Seeds and Evaluators}

\begin{table}[!ht]
\centering
\small
\setlength{\tabcolsep}{2pt}
\begin{tabular*}{\linewidth}{@{\extracolsep{\fill}}llrrr@{}}
\toprule
Dataset / method & Term & Seed 0 & Seed 1 & Seed 2 \\
\midrule
Cars / SimGCD & $A_T$ & $+0.075$ & $+0.503$ & $+0.260$ \\
 & $I$ & $+0.460$ & $+0.780$ & $+0.470$ \\
Cars / SelEx & $A_T$ & $-1.053$ & $-1.145$ & $-1.767$ \\
 & $I$ & $-0.537$ & $-0.612$ & $-0.748$ \\
\midrule
Aircraft / SimGCD & $A_T$ & $+5.874$ & $+4.643$ & $+5.087$ \\
 & $I$ & $+14.173$ & $+9.171$ & $+12.048$ \\
Aircraft / SelEx & $A_T$ & $+15.524$ & $+13.362$ & $+18.657$ \\
 & $I$ & $+29.996$ & $+26.656$ & $+34.053$ \\
\bottomrule
\end{tabular*}
\caption{Refitting effects and interactions by training seed under Lloyd $K$-means (ARI pp), averaged over ten evaluator seeds.}
\label{tab:seed-a}
\end{table}

Across all nine pairs of training seeds, SimGCD has a larger $A_T$ than SelEx on Cars and a smaller $A_T$ on Aircraft (Table~\ref{tab:seed-a}). Each run contributes to three pairs.

\begin{table}[!ht]
\centering
\small
\setlength{\tabcolsep}{3pt}
\begin{tabular*}{\linewidth}{@{\extracolsep{\fill}}lrrrr@{}}
\toprule
Dataset & Lloyd & SSKM & Same sign & Agreement \\
\midrule
Cars & $+1.601$ & $+1.186$ & $75/90$ & $74/90$ \\
Aircraft & $-10.646$ & $-10.835$ & $90/90$ & $90/90$ \\
CUB & $+1.465$ & $+1.463$ & $70/90$ & $69/90$ \\
CIFAR-100 & $-0.369$ & $-0.326$ & $79/90$ & $74/90$ \\
Herbarium19 & $+1.097$ & $+1.057$ & $57/90$ & $53/90$ \\
\bottomrule
\end{tabular*}
\caption{Mean $\deltagap$ (ARI pp) for SimGCD minus SelEx. We cross nine training seed pairs with ten shared evaluator seeds. ``Same sign'' counts SSKM changes with the same sign as the SSKM mean. ``Agreement'' counts combinations for which the two evaluators agree on the sign.}
\label{tab:sskm-robustness}
\end{table}

In the prespecified comparison of Lloyd and SSKM (Table~\ref{tab:sskm-robustness}), the mean shifts agree in sign on all five datasets. The two evaluators agree for all 90 seed combinations on Aircraft but for only 53 on \mbox{Herbarium19}.

\begin{table*}[!t]
\centering
\small
\begin{tabular*}{\textwidth}{@{\extracolsep{\fill}}l rrrc rrrc@{}}
\toprule
& \multicolumn{4}{c}{Lloyd $K$-means} & \multicolumn{4}{c}{Semi-supervised $K$-means} \\
\cmidrule(lr){2-5}\cmidrule(l){6-9}
Ordered method pair & Ref. & Tgt. & Change & Flips & Ref. & Tgt. & Change & Flips \\
\midrule
\multicolumn{9}{@{}l}{\textit{Cars}} \\
Original GCD $-$ SimGCD & $-8.75$ & $-10.81$ & $-2.06$ & 0/9 & $-8.14$ & $-9.67$ & $-1.53$ & 0/9 \\
Original GCD $-$ SelEx & $-15.00$ & $-15.46$ & $-0.46$ & 0/9 & $-12.15$ & $-12.50$ & $-0.35$ & 0/9 \\
AFGCD $-$ SimGCD & $+18.29$ & $+17.40$ & $-0.89$ & 0/9 & $+17.51$ & $+16.27$ & $-1.23$ & 0/9 \\
AFGCD $-$ SelEx & $+12.04$ & $+12.76$ & $+0.71$ & 0/9 & $+13.49$ & $+13.45$ & $-0.05$ & 0/9 \\
RLCD $-$ SimGCD & $+9.37$ & $+9.28$ & $-0.09$ & 0/9 & $+8.54$ & $+8.67$ & $+0.13$ & 0/9 \\
RLCD $-$ SelEx & $+3.13$ & $+4.63$ & $+1.51$ & 0/9 & $+4.52$ & $+5.84$ & $+1.31$ & 2/9 \\
DebGCD $-$ SimGCD & $+11.16$ & $+11.54$ & $+0.38$ & 0/9 & $+9.49$ & $+11.20$ & $+1.72$ & 0/9 \\
DebGCD $-$ SelEx & $+4.91$ & $+6.89$ & $+1.98$ & 0/9 & $+5.47$ & $+8.37$ & $+2.90$ & 0/9 \\
\midrule
\multicolumn{9}{@{}l}{\textit{Aircraft}} \\
Original GCD $-$ SimGCD & $-3.58$ & $+3.13$ & $+6.72$ & 9/9 & $-2.45$ & $+5.09$ & $+7.54$ & 9/9 \\
Original GCD $-$ SelEx & $-4.94$ & $-8.87$ & $-3.93$ & 0/9 & $-4.61$ & $-7.90$ & $-3.30$ & 0/9 \\
AFGCD $-$ SimGCD & $+2.00$ & $+10.89$ & $+8.90$ & 1/9 & $+2.48$ & $+11.90$ & $+9.42$ & 0/9 \\
AFGCD $-$ SelEx & $+0.64$ & $-1.11$ & $-1.75$ & 3/9 & $+0.32$ & $-1.09$ & $-1.41$ & 3/9 \\
RLCD $-$ SimGCD & $+3.59$ & $+3.89$ & $+0.30$ & 0/9 & $+3.65$ & $+5.05$ & $+1.41$ & 0/9 \\
RLCD $-$ SelEx & $+2.23$ & $-8.11$ & $-10.34$ & 6/9 & $+1.49$ & $-7.94$ & $-9.43$ & 6/9 \\
DebGCD $-$ SimGCD & $+4.88$ & $+6.73$ & $+1.85$ & 0/9 & $+4.99$ & $+7.36$ & $+2.36$ & 0/9 \\
DebGCD $-$ SelEx & $+3.53$ & $-5.27$ & $-8.80$ & 6/9 & $+2.83$ & $-5.64$ & $-8.47$ & 6/9 \\
\bottomrule
\end{tabular*}
\caption{ARI gaps on the target view (pp). Ref.\ and Tgt.\ identify the view used for fitting. We subtract the Ref.\ gap from the Tgt.\ gap before rounding. The Flips columns count lead reversals across the nine pairs of training seeds.}
\label{tab:extended-methods}
\end{table*}

\newpage
\section{Additional Methods and Evaluators}

After the primary analysis, we compared four additional methods with SimGCD and SelEx on the same unlabeled examples (Table~\ref{tab:extended-methods}). For RLCD on Aircraft we used the Cars training settings.

\begin{table}[!ht]
\centering
\small
\begin{tabular*}{\linewidth}{@{\extracolsep{\fill}}llrrr@{}}
\toprule
Dataset & Evaluator & Ref. & Tgt. & Change \\
\midrule
COCO & GMM & $-2.68$ & $+0.79$ & $+3.47$ \\
VOC & GMM & $-12.47$ & $-7.50$ & $+4.98$ \\
 & Spectral & $-10.70$ & $-2.23$ & $+8.47$ \\
Cars & GMM & $-23.84$ & $-7.16$ & $+16.68$ \\
 & Ward & $-8.54$ & $-4.63$ & $+3.91$ \\
 & SNC & $-9.44$ & $-6.39$ & $+3.05$ \\
Aircraft & GMM & $-9.35$ & $-11.95$ & $-2.60$ \\
 & Spectral & $-1.10$ & $-11.53$ & $-10.43$ \\
 & Ward & $-2.95$ & $-13.06$ & $-10.12$ \\
 & SNC & $-3.09$ & $-15.10$ & $-12.01$ \\
\bottomrule
\end{tabular*}
\caption{ARI gaps on the target view (pp) under additional evaluators. We use the same method order as in Table~\ref{tab:pair-interaction}.}
\label{tab:extended-evaluators}
\end{table}

In Table~\ref{tab:extended-evaluators}, the GMM has diagonal covariances. Spectral clustering uses a normalized radial basis function kernel and a Nystr\"om extension to the other view. Ward and SNC assign each example to the cluster of its nearest fitted neighbor using Euclidean and cosine distance, respectively. Only SNC uses Old labels.

\newpage
\section{Other Scoring Metrics}

\begin{table}[!ht]
\centering
\small
\begin{tabular*}{\linewidth}{@{\extracolsep{\fill}}llrrrr@{}}
\toprule
Dataset & Metric & $GG$ & $GT$ & $TG$ & $TT$ \\
\midrule
COCO & NMI & $-1.88$ & $+2.35$ & $-2.19$ & $+5.24$ \\
 & ACC & $-2.36$ & $+3.91$ & $+2.30$ & $+6.46$ \\
VOC & NMI & $-2.46$ & $-3.52$ & $-1.43$ & $-1.83$ \\
 & ACC & $-2.47$ & $-2.99$ & $+2.15$ & $+2.72$ \\
Cars & NMI & $-4.39$ & $-3.99$ & $-4.14$ & $-2.56$ \\
 & ACC & $-4.11$ & $-4.20$ & $-3.22$ & $-1.69$ \\
Aircraft & NMI & $-5.95$ & $-6.63$ & $-4.15$ & $-11.09$ \\
 & ACC & $-9.84$ & $-6.53$ & $-6.17$ & $-11.26$ \\
\bottomrule
\end{tabular*}
\caption{Gaps (pp) in the order of Table~\ref{tab:pair-interaction}. For ACC, we keep the mapping from the fitting view fixed.}
\label{tab:secondary-crossing}
\end{table}

\begin{table}[!ht]
\centering
\small
\setlength{\tabcolsep}{5pt}
\begin{tabular*}{\linewidth}{@{\extracolsep{\fill}}llrrr@{}}
\toprule
Dataset & Metric & $A_T^{\mathrm{DINO}}$ & $A_T^{\mathrm{CLIP}}$ & $\deltagap$ \\
\midrule
COCO & NMI & $+4.418$ & $+1.525$ & $+2.893$ \\
COCO & ACC & $+11.425$ & $+8.873$ & $+2.552$ \\
VOC & NMI & $+2.930$ & $+1.245$ & $+1.685$ \\
VOC & ACC & $+2.100$ & $-3.613$ & $+5.713$ \\
\bottomrule
\end{tabular*}
\caption{Changes in target scores and gaps (pp) for the frozen encoders in Table~\ref{tab:secondary-crossing}, averaged over ten seeds.}
\label{tab:frozen-additional-metrics}
\end{table}

Scoring Old and New classes separately gives ARI gap changes of $+4.33$ and $+1.32\pp$ on Cars and $-11.15$ and $-9.05\pp$ on Aircraft, respectively.

\end{document}